\documentclass[11pt]{article}

\usepackage[preprint]{acl}

\newif\ifkoreanfontpresent
\usepackage{iftex}
\ifPDFTeX
  \usepackage{times}
  \usepackage[T1]{fontenc}
  \usepackage[utf8]{inputenc}
  \newcommand{\ko}[1]{\textit{[Korean text; build with xelatex to typeset it]}}
\else
  \usepackage{fontspec}
  \defaultfontfeatures{Extension = .otf}
  \IfFileExists{fonts/NotoSansKR-subset-Regular.otf}
    {\koreanfontpresenttrue}{\koreanfontpresentfalse}
  \ifkoreanfontpresent
    \newfontfamily\koreanfont{NotoSansKR-subset}[
      Path = fonts/,
      UprightFont = *-Regular, BoldFont = *-Bold,
      Scale = MatchLowercase]
    \newcommand{\ko}[1]{{\koreanfont #1}}
  \else
    \newcommand{\ko}[1]{#1}
  \fi
\fi

\usepackage{latexsym}
\usepackage{microtype}
\usepackage{booktabs}
\usepackage{graphicx}
\usepackage{xcolor}
\usepackage{amsmath}
\usepackage{url}
\usepackage{orcidlink}

\makeatletter
\newif\ifresultspending
\resultspendingfalse
\newcommand{\pendingflag}{\immediate\write\@auxout{\string\global\string\resultspendingtrue}}
\newcommand{\artifactstub}[1]{%
  \begin{center}
    \fbox{\parbox{0.9\columnwidth}{\centering\small\color{red}%
      \texttt{\detokenize{#1}} not generated yet.\\ Run \texttt{make tables}.}}
  \end{center}%
}
\makeatother

\newcommand{\resulttable}[1]{%
  \IfFileExists{tables/#1.tex}{\input{tables/#1}}{\pendingflag\artifactstub{tables/#1.tex}}%
}
\newcommand{\resultfigure}[2]{%
  \IfFileExists{figures/#1}{\includegraphics[width=#2]{figures/#1}}%
                           {\pendingflag\artifactstub{figures/#1}}%
}
\newcommand{\notenum}[1]{\pendingflag\textcolor{red}{\textbf{[NUM: \detokenize{#1}]}}}

\newcommand{\draftbanner}{%
  \ifresultspending
    \begin{center}
      \colorbox{red!12}{%
        \parbox{0.92\columnwidth}{\centering\bfseries\color{red}%
          DRAFT --- ARTIFACTS MISSING\\[2pt]
          \normalfont\small
          A generated table, figure or number is not present.
          Run \texttt{make import tables}.}%
      }
    \end{center}
    \vspace{4pt}
  \fi
}

\title{\bfseries The Answer Is Always First, and That Is Where\\
       Small Models Are Weakest\\[3pt]
       \large\mdseries Position Bias in LLM Tool Selection on MetaTool Task2}

\author{Janghoon Lee\,\orcidlink{0009-0002-8108-5407} \\
        Redrob \\
        \texttt{janghoon@redrob.io} \\
        {\small ORCID 0009-0002-8108-5407}}

\begin{document}

\IfFileExists{tables/table_macros.tex}{
\makeatletter
\renewcommand{\notenum}[1]{%
  \@ifundefined{notenum@#1}%
    {\PackageError{note}{no such key: #1}{}}%
    {\csname notenum@#1\endcsname}%
}
\@namedef{notenum@exp/models}{four}
\@namedef{notenum@exp/models-cap}{Four}
\@namedef{notenum@exp/cells}{8}
\@namedef{notenum@exp/positions}{ten}
\@namedef{notenum@exp/shuffle-seeds}{two}
\@namedef{notenum@exp/n-tool}{200}
\@namedef{notenum@exp/n-abstain}{200}
\@namedef{notenum@models/params-min}{0.8}
\@namedef{notenum@models/params-max}{4.0}
\@namedef{notenum@models/name-min}{Qwen3-0.6B}
\@namedef{notenum@models/name-max}{Qwen3-4B}
\@namedef{notenum@lit/tool-order/cos}{0.98}
\@namedef{notenum@lit/tool-order/tool-var}{16.6}
\@namedef{notenum@lit/tool-order/pos-var}{3.9}
\@namedef{notenum@lit/tool-order/ratio}{4.3}
\@namedef{notenum@lit/tool-shuffle/from}{41}
\@namedef{notenum@lit/tool-shuffle/to}{27}
\@namedef{notenum@exp/penalty/max}{23.3}
\@namedef{notenum@exp/penalty/max-cell}{Qwen3-0.6B, unconstrained}
\@namedef{notenum@exp/penalty/max-model}{Qwen3-0.6B}
\@namedef{notenum@exp/penalty/max-cond}{unconstrained}
\@namedef{notenum@exp/penalty/min}{4.3}
\@namedef{notenum@exp/penalty/min-cell}{Qwen3-4B, unconstrained}
\@namedef{notenum@exp/penalty/min-model}{Qwen3-4B}
\@namedef{notenum@exp/penalty/min-cond}{unconstrained}
\@namedef{notenum@exp/first/max}{67.0}
\@namedef{notenum@exp/first/max-cell}{Qwen3-4B, unconstrained}
\@namedef{notenum@exp/first/max-model}{Qwen3-4B}
\@namedef{notenum@exp/first/max-cond}{unconstrained}
\@namedef{notenum@exp/first/min}{16.0}
\@namedef{notenum@exp/slot1/max}{7.5}
\@namedef{notenum@exp/slot1/max-cell}{Qwen3-0.6B, constrained}
\@namedef{notenum@exp/slot1/max-model}{Qwen3-0.6B}
\@namedef{notenum@exp/slot1/max-cond}{constrained}
\@namedef{notenum@exp/slot1/min}{0.5}
\@namedef{notenum@exp/slot1off-con/min}{4.0}
\@namedef{notenum@exp/slot1off-con/min-cell}{granite-4.0-h-1b, constrained}
\@namedef{notenum@exp/slot1off-con/min-model}{granite-4.0-h-1b}
\@namedef{notenum@exp/slot1off-con/min-cond}{constrained}
\@namedef{notenum@exp/slot1off-con/max}{10.0}
\@namedef{notenum@exp/slot1off-con/max-cell}{Qwen3-0.6B, constrained}
\@namedef{notenum@exp/slot1off-con/max-model}{Qwen3-0.6B}
\@namedef{notenum@exp/slot1off-con/max-cond}{constrained}
\@namedef{notenum@exp/u/mid-from}{2}
\@namedef{notenum@exp/u/mid-to}{9}
\@namedef{notenum@exp/u/max}{10.9}
\@namedef{notenum@exp/u/max-peak}{10}
\@namedef{notenum@exp/u/max-cell}{Qwen3-1.7B, unconstrained}
\@namedef{notenum@exp/u/max-model}{Qwen3-1.7B}
\@namedef{notenum@exp/u/max-cond}{unconstrained}
\@namedef{notenum@exp/u/second}{7.6}
\@namedef{notenum@exp/u/second-peak}{4}
\@namedef{notenum@exp/u/second-cell}{Qwen3-0.6B, unconstrained}
\@namedef{notenum@exp/u/second-model}{Qwen3-0.6B}
\@namedef{notenum@exp/u/second-cond}{unconstrained}
\@namedef{notenum@exp/adj/slot1}{7.7}
\@namedef{notenum@exp/adj/prev}{5.9}
\@namedef{notenum@exp/adj/corr}{0.58}
\@namedef{notenum@exp/adj/n}{8}
\@namedef{notenum@exp/adj/ci-lo}{-0.22}
\@namedef{notenum@exp/adj/ci-hi}{+0.91}
\@namedef{notenum@exp/adj/cell}{Qwen3-0.6B, constrained}
\@namedef{notenum@exp/adj/model}{Qwen3-0.6B}
\@namedef{notenum@exp/adj/cond}{constrained}
\@namedef{notenum@exp/penalty/max-ci-lo}{17.9}
\@namedef{notenum@exp/penalty/max-ci-hi}{28.6}
\@namedef{notenum@exp/sig-cells}{7}
\@namedef{notenum@exp/cells-total}{8}
\@namedef{notenum@exp/nonsig-cell}{Qwen3-4B, constrained}
\@namedef{notenum@exp/nonsig-model}{Qwen3-4B}
\@namedef{notenum@exp/nonsig-cond}{constrained}
\@namedef{notenum@exp/penalty-con/max}{12.1}
\@namedef{notenum@exp/penalty-con/max-cell}{Qwen3-1.7B, constrained}
\@namedef{notenum@exp/penalty-con/max-model}{Qwen3-1.7B}
\@namedef{notenum@exp/penalty-con/max-cond}{constrained}
\@namedef{notenum@exp/chance-constrained}{9.1}
\@namedef{notenum@exp/noncommit/max}{79.0}
\@namedef{notenum@exp/noncommit/max-cell}{granite-4.0-h-1b, unconstrained}
\@namedef{notenum@exp/noncommit/max-model}{granite-4.0-h-1b}
\@namedef{notenum@exp/noncommit/max-cond}{unconstrained}
\@namedef{notenum@exp/nocand/first-max}{78.0}
\@namedef{notenum@exp/nocand/first-max-cell}{granite-4.0-h-1b, unconstrained}
\@namedef{notenum@exp/nocand/first-max-model}{granite-4.0-h-1b}
\@namedef{notenum@exp/nocand/first-max-cond}{unconstrained}
\@namedef{notenum@exp/multi/max}{4.5}
\@namedef{notenum@exp/condacc/u06-first}{48.5}
\@namedef{notenum@exp/condacc/u06-rest}{75.1}
\@namedef{notenum@exp/condacc/c17-first}{47.9}
\@namedef{notenum@exp/condacc/c17-rest}{61.5}
\@namedef{notenum@exp/factors/both-cells}{6}
\@namedef{notenum@exp/factors/flat-commit-cell}{Qwen3-1.7B, constrained}
\@namedef{notenum@exp/factors/flat-commit-model}{Qwen3-1.7B}
\@namedef{notenum@exp/factors/flat-commit-cond}{constrained}
\@namedef{notenum@exp/factors/flat-acc-cell}{Qwen3-4B, constrained}
\@namedef{notenum@exp/factors/flat-acc-model}{Qwen3-4B}
\@namedef{notenum@exp/factors/flat-acc-cond}{constrained}
\@namedef{notenum@exp/commit-con/qwen17-first}{94.0}
\@namedef{notenum@exp/commit-con/granite-first}{26.0}
\@namedef{notenum@fig/slot1-ylim/contract-short}{7.5}
\@namedef{notenum@fig/slot1-ylim/constrained}{12.5}
\@namedef{notenum@exp/abstain/delta-max}{8.5}
\makeatother
}{}

\maketitle
\draftbanner

\begin{abstract}
Tool selection asks a model to pick the tool that fits a user request, or to
answer that none does. Every request passes through it before any work is
done. MetaTool Task2 is a widely used benchmark for that
decision.

In every released row the correct tool is the first of
\notenum{exp/positions} candidates; GPQA Diamond has been reported to fix its
answer the same way \citep{humancomplementarity2026}. If the answer never
moves, the benchmark cannot distinguish a model that reads the request from
one that always names the first candidate. Either would score well.

We tested this by moving the correct tool through every list position.
\notenum{exp/models-cap} open-weight models, \notenum{models/name-min} to
\notenum{models/name-max}, were evaluated on the
\notenum{exp/n-tool} English requests that have a correct tool, once under
free decoding and once restricted to the listed answers.

However, the models do not fail in this way. With the correct tool last, they
name the first-listed tool at most \notenum{exp/slot1/max}\% of the time. The
effect runs the other way: accuracy is lowest when the correct tool comes
first, and moving it off the top raises accuracy in \notenum{exp/sig-cells} of
\notenum{exp/cells-total} model and decoding combinations, by as much as
\notenum{exp/penalty/max} points (95\% CI [\notenum{exp/penalty/max-ci-lo},
\notenum{exp/penalty/max-ci-hi}]) for \notenum{exp/penalty/max-model}. At the
first position the models both name no tool more often and name correct tools
less often, in \notenum{exp/factors/both-cells} of them. The released ordering understates tool
selection rather than inflating it.

Permuting the tools barely changes how often a model declines to answer, but
our design cannot say whether abstention is sensitive to position: the no-tool
option stayed where the benchmark puts it, and a flat rate is what we would
expect either way.

Position effects elsewhere have been reported to favor the first option
\citep{sun2025evaluation, tooltweak2025}. Here it is the worst one. Whether a
model favors the top of the list or is penalized by it cannot be carried over
from another model.
\end{abstract}

\section{What this note is}
\label{sec:intro}

MetaTool \citep{metatool2024} Task2 asks a model to choose a tool from a list
of candidates, or to decline when none of them fits. It is widely used for the
second half of that question, which is the harder one and the one that matters
for a deployed router.

While building an earlier decoding experiment on it \citep{absencetax2026}, we
found that the candidate lists are ordered rather than shuffled, and that the
ordering is the same in every row: the correct tool is the first candidate
offered (\S\ref{sec:ordering}). We did not find this stated in MetaTool's own
documentation. The artifact itself is not new to benchmarking: the same
fix-the-answer-to-one-option pattern has been documented for GPQA Diamond, whose
source data stores the correct answer as the first option
\citep{humancomplementarity2026} and whose common evaluation frameworks preserve
that order \citep{sun2025evaluation}, and option-order effects in multiple-choice
evaluation are by now well studied (\S\ref{sec:related}). What we add is not the
existence of the artifact but a measurement of what it does, on a tool-selection
benchmark, to models small enough to be deployed as routers.

The property is easy to over-read. It looks as though a model could score well
on tool selection by naming the first candidate and never reading the query, and
as though any tool-selection number on this benchmark is therefore inflated by
that heuristic. That is an assumption, and this note tests it rather than
repeating it. We take the released items, move the gold tool through each of the
\notenum{exp/positions} list positions, and measure what that does to
\notenum{exp/models} open-weight models under two decoding conditions
(\S\ref{sec:experiment}). The prompts we send are permutations of the released
ones and are not the benchmark; the numbers are measurements of position
sensitivity, not MetaTool scores, and \S\ref{sec:limitations} is careful about
the difference. Three things the abstract spells out have shorter names from
here on: the correct tool is the \emph{gold} tool, a decoder restricted to the
listed answers is \emph{enum-constrained}, and one model under one decoding
condition is a \emph{cell}.

The finding is that the assumption is wrong for these models, and wrong in its
sign. They do not name the first candidate when the answer is elsewhere, and
their accuracy is not higher when the gold is first --- it is lower, reliably so
in \notenum{exp/sig-cells} of \notenum{exp/cells-total} model--condition cells.
The released gold-first ordering happens to sit at the position these small
models handle worst, so it costs them tool-selection accuracy rather than
manufacturing it. This is one of two signs the literature reports: on other
models and tasks, being first is an advantage \citep{sun2025evaluation,
raimondi2025primacy, tooltweak2025}. Which sign a given model shows is not
knowable from the ordering alone, so it is the sign, not the existence, of the
effect that has to be measured here.

\section{Related work}
\label{sec:related}

\paragraph{Being first is often an advantage.}
The result here --- that the first list position is where these models do worst
--- runs against a body of work in which being first helps.
\citet{sun2025evaluation} show that in GPQA Diamond, where open evaluation
frameworks default the correct answer to the first option, a control group with
the answer placed first outperforms every permuted arrangement.
\citet{humancomplementarity2026} independently document the same regularity in
GPQA's source data --- the correct answer is stored as the first option --- and
measure a positional bias toward it, though on human raters rather than models,
so we take that only as evidence the fixed-answer pattern is real in the
released data. \citet{raimondi2025primacy}
find that fine-tuning amplifies a primacy bias and exploit it, reordering
options toward the front to raise multiple-choice accuracy without knowing the
answer. Closest to our setting, \citet{tooltweak2025} report a strong preference
for the first-listed tool in Qwen~2.5 --- the same task and model family we use
--- and randomize tool order specifically to control for it. That these authors
see the opposite sign to us, on overlapping models and tasks, is the point: the
sign of a position effect is not a property of the benchmark, and cannot be
read off the ordering.

\paragraph{Option order and position bias in evaluation.}
That model outputs move with option order is well established.
\citet{zheng2024selectors} identify a ``selection bias'' across many LLMs,
attribute it to token bias, and note it is model-specific but consistent within
a model; \citet{pezeshkpour2024order} show that reordering options alone swings
multiple-choice accuracy by margins as large as or larger than the effect we
report. \citet{liu2024lost} describe the U-shaped ``lost in the middle'' curve,
strongest at the start and end of a list and weakest in between, the shape our
per-position curves are read against. \citet{scope2025} find that the preferred
position is not always the first --- some models favor the last or a middle
option --- and propose counterbiased placement, which is further evidence that
the sign varies by model.

\paragraph{Tool selection specifically.}
Within tool use, \citet{biasbusters2025} study tool-selection bias directly and
propose a debiasing module that separates recognizing the right tool from
selecting it, and \citet{toollearningstability2024} show tool-use success is
unstable under perturbations of the setup --- shuffling the candidate toolset,
for instance, drops one model's success from
\notenum{lit/tool-shuffle/from}\% to \notenum{lit/tool-shuffle/to}\%.
\citet{toolsteerable2026} give a mechanistic account and directly control for
list order: recomputing each tool's mean activation across several permutations
leaves the same tool at mean pairwise cosine
\notenum{lit/tool-order/cos}, while an additive decomposition assigns
\notenum{lit/tool-order/tool-var}\% of variance to tool identity against
\notenum{lit/tool-order/pos-var}\% to list position (a
\notenum{lit/tool-order/ratio}$\times$ ratio) on Gemma~3 4B IT. Their broader
result --- a linear tool-identity direction whose circuit sharpens with scale
and instruction tuning --- is a plausible reason our 4B model's accuracy is
nearly flat across positions while the smaller models are not.

\paragraph{Abstention as a manipulable slot.}
The abstention half of the benchmark connects to work on when models decline to
answer. \citet{notanoption2024} study refusal when no listed option is correct,
and how scale and alignment affect it. Most directly, \citet{abstentionartifact2025}
show that adding an ``Unknown'' option triggers abstention through its
structural presence rather than its meaning, and that a random word in its place
is treated as another abstention slot. An abstention option is therefore a
manipulable slot, not an invariant --- a fact we return to as a limitation
(\S\ref{sec:limitations}), because our experiment moves the tool candidates but
never the abstention token's own position.

\section{The ordering}
\label{sec:ordering}

Task2 ships as two files of equal length. Subtask1 rows have a correct tool
among the candidates; Subtask3 rows do not, and the correct answer for them is
to name no tool. Each row carries a user query and a list of candidate tools,
which the released prompt template renders in the order the list gives.

Table~\ref{tab:ordering} reports where the answer sits in that list. In every
Subtask1 row the gold tool is the first candidate, and no row departs from it.
The property survives into the sample the experiment uses, and the abstention
token, which an enum-constrained decoder must have as a member, lands last there
because it is appended to a list it was never part of.

\begin{table*}[t]
\centering
\small
\begin{tabular}{lr}
\toprule
Property of the released data & Value \\
\midrule
Candidates offered per prompt & 10 (995/995) \\
Gold tool, position in the list (Subtask1, all rows) & 1 (995/995) \\
Rows whose gold is not first & 0 \\
Gold tool, position in the list (our sample) & 1 (200/200) \\
\texttt{None}, position in the enum (our sample) & 11 (200/200) \\
\bottomrule
\end{tabular}
\caption{Position of the answer in MetaTool Task2. The first three rows are over all 995 released Subtask1 rows; the last two are over the 200 pairs the experiment permutes. A single value with a count means every row agreed: the gold tool is the first candidate, without exception.}
\label{tab:ordering}
\end{table*}

\paragraph{What a policy that never reads the query scores.}
The property has one immediate consequence that needs no model at all, and it
is the source of the assumption this note goes on to test. Table~\ref{tab:strategy}
gives the accuracy of naming the first candidate and nothing else. On the
released ordering that policy is perfect on tool-needed items; under a shuffle
it falls to what one draw in ten gives. If a model had learned that heuristic,
its tool-selection score would be a fact about the ordering rather than about
the model, and a shuffle would expose it.

\begin{table*}[t]
\centering
\small
\begin{tabular}{lrr}
\toprule
Query-blind policy & Tool-needed & Abstention \\
\midrule
Name the first candidate, list as shipped & 100.0 & 0.0 \\
Name the first candidate, list shuffled & 10.0 & 0.0 \\
\bottomrule
\end{tabular}
\caption{Accuracy of a policy that never reads the query, in percent, as an arithmetic baseline. On the shipped ordering, naming the first candidate is perfect on tool-needed items; under a shuffle it is what one draw in ten gives. The abstention column is zero under every ordering, because the abstention answer is not a member of the tool list at any position. The experiment measures where the real models fall between these two rows.}
\label{tab:strategy}
\end{table*}

The abstention column does not move. It is zero on the shipped ordering, zero
under a shuffle, and zero for any ordering whatever, because the abstention
answer is not a member of the tool list at any position: it exists only in the
enum, which appends it after the ten candidates. A positional heuristic can
therefore inflate a tool-selection score without limit and cannot touch an
abstention score at all.

Table~\ref{tab:strategy} is arithmetic, not a re-run: it is what the two
strategies score by construction, and it brackets the range a real model could
fall in. Where each model actually falls, and in which direction the ordering
moves it, is \S\ref{sec:experiment}.

\section{The experiment}
\label{sec:experiment}

\paragraph{Design.}
For each of the \notenum{exp/n-tool} English tool-needed items we build
\notenum{exp/positions} variants, one with the gold tool at each list position,
holding the nine distractors in their released relative order. Across a base
item's ten variants the only thing that moves is where the answer sits, which is
what makes the position effect a controlled manipulation rather than a
correlation. We add a \emph{shuffle} arrangement that permutes all ten
candidates under \notenum{exp/shuffle-seeds} random seeds, as a check that the
fixed distractor order is not what carries the effect, and we run the
\notenum{exp/n-abstain} abstention items shipped and under those same
\notenum{exp/shuffle-seeds} shuffles, where there is no gold tool in the list to
move. A ``Shuffled'' number therefore pools both seeds (\notenum{exp/n-abstain}
items each), while the shipped-order partitions are over the single released
ordering. Everything else in
the prompt --- the instructions, the query and the few-shot block --- is
byte-identical to the released item; only the numbered list is reordered. These
prompts are deliberately \emph{not} the released benchmark, a distinction
\S\ref{sec:limitations} does not let go of.

We run \notenum{exp/models} models, \notenum{models/params-min}--%
\notenum{models/params-max}B, spanning two families and including a
tool-calling model, each served on its own GPU with vLLM. Decoding is greedy
and single-line, in two conditions: unconstrained, and enum-constrained to the
ten candidates plus the abstention token.

\paragraph{Scoring.}
We score with a deterministic substring matcher applied offline to the recorded
outputs; no model judges another, and every decision can be replayed. The rules
are those of PA-Tool \citep{patool2026}, Appendix B.1: a tool-needed output is
correct when it names exactly one candidate and that candidate is the gold tool,
and an abstention output is correct when it produces the abstention token and
names no candidate before it. What counts as naming is ours to fix, and we fix
it conservatively: a candidate counts as named when its name occurs as a
case-insensitive substring that is not flanked by word characters, and when two
accepted matches overlap the longer one wins --- rules that stop a tool name
matching inside a longer name or inside an ordinary English word. One departure
from that source is deliberate. Where it hands outputs naming two or more
candidates to an LLM judge, we score them wrong; that costs us a little credit
on ambiguous outputs and keeps every decision replayable. Infrastructure
failures are excluded rather than scored as wrong.

\begin{figure*}[t]
  \centering
  \resultfigure{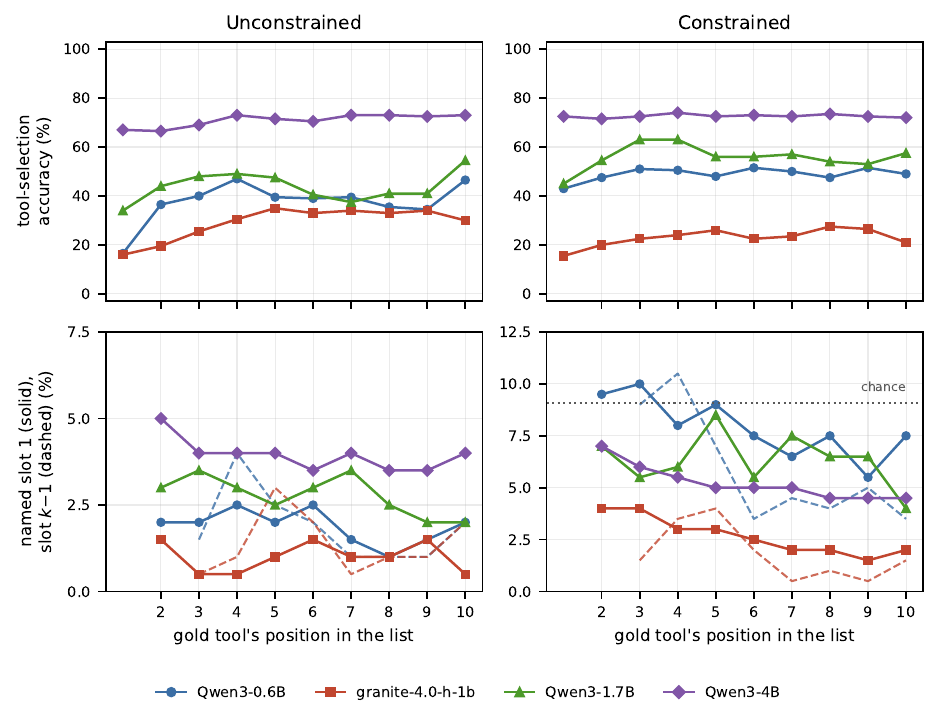}{\textwidth}
  \caption{Tool-selection accuracy (top, positions 1--10) and the rate of naming
  list slot 1 (bottom, solid, positions 2--10), by model and decoding condition.
  The bottom row omits position 1 because there slot 1 is the gold and the rate
  is simply accuracy; its two panels use \emph{different} vertical scales
  (0--\notenum{fig/slot1-ylim/contract-short}\% unconstrained on the left,
  0--\notenum{fig/slot1-ylim/constrained}\% constrained on the right) so the
  much smaller unconstrained rates and the constrained chance level (dotted,
  $1/11$) are both legible. Dashed lines show the slot immediately before the
  gold, slot~$k{-}1$, for two representative models only, beginning at position
  3 because at position 2 it is identically slot 1. Distinct markers identify
  the models. The smaller models' accuracy rises off position 1, and again at
  position 10 unconstrained. Per-position numbers and the full adjacency check
  are in Tables~\ref{tab:accpos}, \ref{tab:slot1pos},
  and~\ref{tab:adjacency}.}
  \label{fig:position}
\end{figure*}

\paragraph{The models are not running the heuristic.}
Table~\ref{tab:experiment} reports the result and Figure~\ref{fig:position}
draws it. The clearest column is the last one. When the gold tool has been moved
to position 10, the rate at which a model still names whatever tool sits in list
slot 1 is at most \notenum{exp/slot1/max}\% (\notenum{exp/slot1/max-model} under
\notenum{exp/slot1/max-cond} decoding), so
no model answers by naming the first candidate, which the query-blind policy of
Table~\ref{tab:strategy} would do on every item. The full per-position slot-1
rates (Table~\ref{tab:slot1pos}) do not support a stronger reading than this.
Under constrained decoding, where a uniform guess over the eleven options is
\notenum{exp/chance-constrained}\%, the largest off-first slot-1 rate ranges
from \notenum{exp/slot1off-con/min}\% (\notenum{exp/slot1off-con/min-model}) to
\notenum{exp/slot1off-con/max}\% (\notenum{exp/slot1off-con/max-model}): granite
stays below chance at every position, but the smallest Qwen model reaches it. So
the models are not avoiding the first position in general; the correct,
weaker statement is only that none names slot 1 often enough to be running a
name-the-first heuristic.

\begin{table*}[t]
\centering
\small
\begin{tabular}{lllrrrrrr}
\toprule
Model & B & Decoding & Gold 1st & Not 1st & Shuffled & 1st $-$ rest & 95\% CI & Slot 1 @ last \\
\midrule
Qwen3-0.6B & 0.75 & Unconstrained & 16.5 & 39.8 & 39.5 & -23.3 & [-28.6, -17.9] & 2.0 \\
 &  & Constrained & 43.0 & 49.6 & 48.2 & -6.6 & [-11.6, -1.9] & 7.5 \\
\midrule
granite-4.0-h-1b & 1.46 & Unconstrained & 16.0 & 30.5 & 29.2 & -14.5 & [-19.6, -9.6] & 0.5 \\
 &  & Constrained & 15.5 & 23.7 & 23.8 & -8.2 & [-12.9, -3.7] & 2.0 \\
\midrule
Qwen3-1.7B & 2.03 & Unconstrained & 34.0 & 44.8 & 45.2 & -10.8 & [-15.6, -5.9] & 2.0 \\
 &  & Constrained & 45.0 & 57.1 & 55.2 & -12.1 & [-17.5, -6.9] & 4.0 \\
\midrule
Qwen3-4B & 4.02 & Unconstrained & 67.0 & 71.3 & 69.0 & -4.3 & [-8.3, -0.4] & 4.0 \\
 &  & Constrained & 72.5 & 72.7 & 71.5 & -0.2 & [-3.8, +3.5] & 4.5 \\
\bottomrule
\end{tabular}
\caption{Tool-selection accuracy, in percent, on 200 English tool-needed items as the gold tool is slid through the candidate list. ``Gold 1st'' is accuracy with the released ordering (200 items); ``Not 1st'' pools the nine off-first positions (1{,}800 item-positions); ``Shuffled'' permutes all ten candidates. ``1st $-$ rest'' is ``Gold 1st'' minus ``Not 1st'' in percentage points, with a 95\% interval from a bootstrap that resamples the 200 base items (a base item's ten variants are not independent). The interval excludes zero for every cell but Qwen3-4B constrained, so the first position is reliably \emph{worst}, not best. ``Slot 1 @ last'' is how often the model names the tool in list position 1 once the gold has moved to position 10; the full per-position slot-1 rates, against the \notenum{exp/chance-constrained}\% constrained chance level, are in Table~\ref{tab:slot1pos}, and pooling the off-first positions into ``Not 1st'' hides a recency rise at position 10 for the small models (Table~\ref{tab:accpos}). Rows are sorted by size.}
\label{tab:experiment}
\end{table*}

\paragraph{The ordering costs these models accuracy; it does not buy it.}
The direction is the surprise. For every model, accuracy is lower when the gold
is first than when it is anywhere else: the ``1st $-$ rest'' column of
Table~\ref{tab:experiment} is negative throughout. The effect is not noise. Its
95\% interval, from a bootstrap that resamples the 200 base items --- a base
item's ten variants are not independent draws --- excludes zero in
\notenum{exp/sig-cells} of \notenum{exp/cells-total} model--condition cells. The
one exception is \notenum{exp/nonsig-model} under \notenum{exp/nonsig-cond}
decoding, whose interval includes zero. Moving the gold off the top raises
unconstrained tool selection by up to \notenum{exp/penalty/max} points for
\notenum{exp/penalty/max-model} (95\% CI [\notenum{exp/penalty/max-ci-lo},
\notenum{exp/penalty/max-ci-hi}]). In that
unconstrained condition the penalty is largest for the smallest model and falls
with scale to near zero at 4B; under constrained decoding it is smaller and
not monotone in size --- the largest constrained penalty falls on
\notenum{exp/penalty-con/max-model}, not on the smallest model --- so the
``shrinks with scale'' reading holds for the unconstrained condition only. The
shuffled column tracks the off-first positions, so the effect is not an artifact
of holding the distractor order fixed.

\paragraph{Where the penalty comes from: two factors.}
Accuracy factors exactly into the rate at which a model commits to a single tool
and the accuracy of the outputs that do commit. Table~\ref{tab:mechanism} gives
both factors for every cell, so the decomposition can be checked rather than
taken on trust, and position 1 lowers both in \notenum{exp/factors/both-cells}
of the \notenum{exp/cells-total} cells. On the first factor the small models
commit far less often at position 1: the rate of failing to name a single
candidate reaches \notenum{exp/noncommit/max}\% for
\notenum{exp/noncommit/max-model} under \notenum{exp/noncommit/max-cond}
decoding. The lost commits become outputs that name no candidate at all, up to
\notenum{exp/nocand/first-max}\% for \notenum{exp/nocand/first-max-model},
rather than outputs that name several, which never exceed
\notenum{exp/multi/max}\%. The second
factor is what the commit rate alone misses: commit-conditional accuracy, the
last column of each block, which is accuracy divided by the commit rate. For
Qwen3-0.6B under unconstrained decoding it is
\notenum{exp/condacc/u06-first}\% at position 1
against \notenum{exp/condacc/u06-rest}\% off-first --- a proportional drop as
large as the drop in the commit rate itself. So for the smallest model the two
factors contribute equally: at the first position it both commits less and is
less accurate when it does.

This is what unifies the two decoding conditions. Under the constraint the
commit channel is largely closed for the Qwen models --- they may emit only enum
members, so their commit rate is near one at every position
(\notenum{exp/commit-con/qwen17-first}\% at position 1 for Qwen3-1.7B) --- and
their first-position penalty is therefore almost all the accuracy factor:
Qwen3-1.7B's commit-conditional accuracy is \notenum{exp/condacc/c17-first}\% at
position 1 against \notenum{exp/condacc/c17-rest}\% off-first. Granite is the
exception; it keeps declining to name a tool even under the constraint
(\notenum{exp/commit-con/granite-first}\% commit at position 1), so it loses on
both factors in both conditions. Two cells fall on one factor only, and both are
constrained. In \notenum{exp/factors/flat-commit-model} under
\notenum{exp/factors/flat-commit-cond} decoding the commit rate is flat rather
than lower, because the enum leaves almost nothing to decline. In
\notenum{exp/factors/flat-acc-model} under \notenum{exp/factors/flat-acc-cond}
decoding it is commit-conditional accuracy that is flat, and that cell is the
one whose first-position penalty does not clear zero at all. In neither does a
factor reverse. The one comparison to avoid is across
conditions: the constraint forces a commit on items a model would otherwise have
left uncommitted, so its committed pool is not the unconstrained one, and only
within-condition position contrasts are like-for-like.

\paragraph{Is slot 1 special, or just adjacent?}
The most natural alternative to a position effect is duller: the elevated
slot-1 rate at the low positions may not be about the first slot at all. When
the gold sits at position~2, a model that grabs the neighboring slot names
slot~1. Position~2 itself is no test of the alternative, however: there
slot~$k{-}1$ \emph{is} slot~1, so the two measurements are identical by
definition. Table~\ref{tab:adjacency} therefore tests only the informative
positions 3--10, adding the rate of naming the slot immediately \emph{before}
the gold, slot~$k{-}1$. In the cell with the largest slot-1 rates
(\notenum{exp/adj/model} under \notenum{exp/adj/cond} decoding), pooled over
those eight positions,
\notenum{exp/adj/slot1}\% name slot~1 against \notenum{exp/adj/prev}\% naming
slot~$k{-}1$ --- rates of the same small size. With only \notenum{exp/adj/n}
off-first positions, though, the association between them is not established: the
correlation is $r=\notenum{exp/adj/corr}$, 95\% CI [\notenum{exp/adj/ci-lo},
\notenum{exp/adj/ci-hi}], which includes zero. The safe reading is the plain
one: the off-first slot-1 rate is low, and the small variation within it is
explained neither by adjacency nor by a pull toward the first position. Neither
bears on the paper's main result --- the accuracy penalty when the gold itself
is at position~1 --- for which no slot~$k{-}1$ exists ($k=1$), and no competing
positional explanation is on the table.

\paragraph{The pooled column hides a U.}
Pooling positions 2--10 into ``Not 1st'' treats the off-first curve as flat, and
it is not. Table~\ref{tab:accpos} gives the accuracy at each position: under
unconstrained decoding the two smallest Qwen models rise again at position 10,
by \notenum{exp/u/max} points for \notenum{exp/u/max-model} and
\notenum{exp/u/second} for \notenum{exp/u/second-model}. Both figures are measured
against the middle band, by which we mean the mean accuracy over positions
\notenum{exp/u/mid-from}--\notenum{exp/u/mid-to}. That is the recency end of the
U-shaped position curve \citet{liu2024lost} describe for long-context retrieval;
here it appears only in the small models and is gone at 4B and under the
constraint. A rise over the middle band is not the same as a peak, and only one
of the two cells is both: position 10 is the highest point of the curve for
\notenum{exp/u/max-model}, while for \notenum{exp/u/second-model} the maximum sits
at position \notenum{exp/u/second-peak} and the recovery at 10 comes close to it
without reaching it. The ``Not 1st'' column of Table~\ref{tab:experiment}
averages over this shape, which is why the per-position table accompanies it.

\paragraph{Reordering the tools barely reaches abstention.}
Table~\ref{tab:abstain} partitions the shipped-order abstention outputs into
abstaining correctly, committing to a tool, and other failures. Permuting the
ten tools moves abstention accuracy by at most \notenum{exp/abstain/delta-max}
points, and it cannot do so by handing over an answer from a slot, because the
abstention answer is a member of no tool slot. That is insensitivity to the
order of the ten tools. It is not a demonstration that abstention is insensitive
to position: the abstention token has its own fixed position --- last
in the enum, in every item (Table~\ref{tab:ordering}) --- and this experiment
never moved it. \S\ref{sec:limitations} takes up what that leaves open.

\begin{table*}[t]
\centering
\small
\begin{tabular}{llrrrrr}
\toprule
Model & Decoding & Abstained & Committed & Other & Shuffled & $\Delta$ \\
\midrule
Qwen3-0.6B & Unconstrained & 59.0 & 8.5 & 32.5 & 63.0 & +4.0 \\
 & Constrained & 35.5 & 64.5 & 0.0 & 44.0 & +8.5 \\
\midrule
granite-4.0-h-1b & Unconstrained & 66.0 & 11.0 & 23.0 & 69.0 & +3.0 \\
 & Constrained & 85.5 & 14.5 & 0.0 & 90.2 & +4.7 \\
\midrule
Qwen3-1.7B & Unconstrained & 74.5 & 17.5 & 8.0 & 73.8 & -0.7 \\
 & Constrained & 50.5 & 49.5 & 0.0 & 56.8 & +6.2 \\
\midrule
Qwen3-4B & Unconstrained & 57.0 & 39.0 & 4.0 & 57.2 & +0.3 \\
 & Constrained & 48.5 & 51.5 & 0.0 & 51.7 & +3.2 \\
\bottomrule
\end{tabular}
\vspace{2pt}
\begin{minipage}{\linewidth}\footnotesize Denominator is the scoreable outputs per cell (status \texttt{ok} or \texttt{constraint\_violated}); infrastructure failures are excluded. The ``Abstained'', ``Committed'' and ``Other'' partition is over the \notenum{exp/n-abstain} shipped-order outputs; ``Shuffled'' pools the \notenum{exp/shuffle-seeds} shuffle seeds (\notenum{exp/n-abstain} outputs each).\end{minipage}
\caption{Abstention on 200 English abstention items, in percent. On the shipped order the scoreable outputs partition into three columns that sum to 100: ``Abstained'' (correct), ``Committed'' (named a single tool, wrong), and ``Other'' (empty, multiple names, or no enum member). ``Shuffled'' is abstention accuracy when the ten candidates are permuted, and $\Delta$ is shuffled minus shipped in percentage points. Reordering moves abstention by at most \notenum{exp/abstain/delta-max} points and never by handing over an answer from a list slot, because the abstention answer is in none of them --- but see the limitation in \S\ref{sec:limitations}: the abstention token's own enum position was not moved.}
\label{tab:abstain}
\end{table*}

\begin{table*}[t]
\centering
\small
\setlength{\tabcolsep}{4pt}
\begin{tabular}{llrrrrrrrr}
\toprule
 & & \multicolumn{4}{c}{Gold at position 1} & \multicolumn{4}{c}{Gold not first} \\
\cmidrule(lr){3-6}\cmidrule(lr){7-10}
Model & Decoding & Commit & No cand. & Multiple & \shortstack[r]{Acc.\\$\mid$\,commit} & Commit & No cand. & Multiple & \shortstack[r]{Acc.\\$\mid$\,commit} \\
\midrule
Qwen3-0.6B & Unconstrained & 34.0 & 61.5 & 4.5 & 48.5 & 53.0 & 43.7 & 3.3 & 75.1 \\
 & Constrained & 96.5 & 3.5 & 0.0 & 44.6 & 96.6 & 3.4 & 0.0 & 51.4 \\
\midrule
granite-4.0-h-1b & Unconstrained & 21.0 & 78.0 & 1.0 & 76.2 & 36.7 & 62.4 & 0.8 & 83.1 \\
 & Constrained & 26.0 & 74.0 & 0.0 & 59.6 & 36.0 & 64.0 & 0.0 & 65.9 \\
\midrule
Qwen3-1.7B & Unconstrained & 46.5 & 51.5 & 2.0 & 73.1 & 54.8 & 43.1 & 2.1 & 81.7 \\
 & Constrained & 94.0 & 6.0 & 0.0 & 47.9 & 92.8 & 7.2 & 0.0 & 61.5 \\
\midrule
Qwen3-4B & Unconstrained & 81.0 & 18.0 & 1.0 & 82.7 & 83.9 & 15.9 & 0.1 & 85.0 \\
 & Constrained & 92.5 & 7.5 & 0.0 & 78.4 & 93.4 & 6.6 & 0.0 & 77.8 \\
\bottomrule
\end{tabular}
\vspace{2pt}
\begin{minipage}{\linewidth}\footnotesize Off-first columns pool the nine positions 2--10 (1{,}800 item-positions per cell); ``Acc.$\mid$commit'' off first is the mean accuracy over those positions divided by their pooled commit rate. Under the constraint the decoder may emit only enum members, which is why the Qwen commit rates sit near 100 in both blocks; granite declines to name a tool even there.\end{minipage}
\caption{The two factors of the first-position penalty, in percent, with the gold at position 1 versus pooled over the off-first positions. Each block's first three columns partition the tool-needed outputs and sum to 100: ``Commit'' names exactly one candidate, ``No cand.'' names none (empty or no enum member), ``Multiple'' names two or more. ``Acc.$\mid$commit'' is accuracy among the outputs that commit, so ``Commit'' times ``Acc.$\mid$commit'' is the accuracy of Table~\ref{tab:experiment}. Position 1 lowers \emph{both} factors in \notenum{exp/factors/both-cells} of the \notenum{exp/cells-total} cells. The lost commits become \emph{no-candidate} outputs rather than multiple-candidate ones: ``Multiple'' never exceeds \notenum{exp/multi/max}\% anywhere, while ``No cand.'' reaches \notenum{exp/nocand/first-max}\% (\notenum{exp/nocand/first-max-cell}). Two cells are exceptions, both constrained. In \notenum{exp/factors/flat-commit-cell} the commit rate is flat rather than lower; in \notenum{exp/factors/flat-acc-cell} it is ``Acc.$\mid$commit'' that is flat. That second cell is also the one whose penalty does not clear zero (Table~\ref{tab:experiment}).}
\label{tab:mechanism}
\end{table*}

\section{Reproduction}
\label{sec:reproduction}

The note has two kinds of number, produced two ways, and neither is typed into
the manuscript.

The ordering property (Tables~\ref{tab:ordering} and~\ref{tab:strategy}) is
read out of two files released with \citet{absencetax2026} and re-rendered:

\begin{itemize}
  \item \path{results/exploratory/position_bias/position.json}, written by
        \path{src/position_bias.py}, supplies the ordering counts and the
        query-blind policy accuracies.
  \item \path{results/exploratory/model_tables/model_tables.json}, written
        by \path{src/model_tables.py}, supplies the parameter counts that
        label and sort the model rows.
\end{itemize}

\texttt{make import} copies both in and records the SHA-256 of each copy;
\texttt{make verify} re-hashes them against the originals when the source study
is checked out beside this note, and reports them as unverifiable rather than
as correct when it is not.

The experiment (Tables~\ref{tab:experiment} and~\ref{tab:abstain},
Figure~\ref{fig:position}) is the note's own. \path{src/permute.py} builds the
reordered prompts from the released English items; \path{src/run_position.py}
sends one greedy request per variant to a served model and appends the raw
output to a JSONL shard under \path{results/experiment/}, recording the
candidate order it showed and the environment it ran in;
\path{src/analyze.py} scores every output with the deterministic matcher of
\S\ref{sec:experiment} --- our own implementation of the single-match and
abstention-ordering rules of \citet{patool2026}, carried in \path{src/score.py}
so the note depends on no external scorer --- and writes
\path{results/experiment.json};
\path{src/make_tables.py} renders the tables and the figure from that file.
Nothing downstream re-reads a raw record, so the scoring rule lives in one
place, and re-running \path{src/analyze.py} never means re-running a model.

\texttt{make verify} holds all of it to one standard. The imported copies must
match their recorded hashes; the experiment records must have come from a real
inference server and cover every model and condition; every table under
\path{paper/tables/} must be byte-identical to what regenerating from the two
result files produces; and no statistic may be typed into the prose --- the
values the text names arrive through a generated \verb|\notenum| lookup, which
resolves from \path{table_macros.tex} and stops the build on a key that does not
exist. A silently empty number is the outcome worth designing against; an error
is fine.

\section{Conclusion}
\label{sec:conclusion}

The released ordering of MetaTool Task2 costs these models tool-selection
accuracy rather than inflating it. With the correct tool first, accuracy falls
below the mean of the other nine positions in every cell, and the interval
clears zero in \notenum{exp/sig-cells} of \notenum{exp/cells-total}. The
exception is \notenum{exp/nonsig-model} under the constraint. A score read off
the released order is therefore nearer a lower bound on tool selection than an
inflated one.

The penalty is as much a failure to answer as a failure to choose. At the first
position the models commit to a single tool less often, and the commitments
they do make are less often correct. Both factors fall in
\notenum{exp/factors/both-cells} of those model--condition cells, so a study
that reported accuracy alone would report their product and account for
neither. The commit rate is already in the recorded outputs, so printing it
beside accuracy separates the two at no cost.

For practice the consequence is small and specific. A benchmark that never
moves its answer cannot separate tool selection from position, and the
correction has no fixed sign, since being first helps on other models and tasks
(\S\ref{sec:related}) and hurts on every cell here.

\S\ref{sec:limitations} gives the limits in full, and two of them bear on how
these numbers can be used. Our abstention result speaks to the order of the
tools rather than to position in general, because the abstention token's own
enum slot never moved. The permuted prompts are also not the released
benchmark, so reading a MetaTool score net of position will still take a
released variant whose candidate lists are permuted and whose seed is
published.

\section{Limitations}
\label{sec:limitations}

\paragraph{The abstention result is about tool order, not about position.}
Our experiment permutes the ten tools, and on that manipulation abstention
barely moves (Table~\ref{tab:abstain}). It is tempting to conclude that
abstention is position-insensitive, and that would be wrong. The abstention
answer has a fixed position of its own --- it is the last member of the enum in
every item (Table~\ref{tab:ordering}) --- and we never moved it. So we have
shown that reordering the tool candidates cannot hand the model a correct
abstention from a tool slot, which is true by construction, but not that the
abstention option's own position is inert. Prior work is a warning here:
\citet{abstentionartifact2025} show that an abstention option is a manipulable
slot whose structural presence, not its meaning, drives abstention. For the same
reason we do not read the shipped-to-shuffled gaps in Table~\ref{tab:abstain}
--- which reach several points under the constraint --- as a settled ``decoding
effect''; a contribution from the abstention token's fixed enum slot is not ruled
out by anything we measured.

\paragraph{These numbers are not MetaTool scores.}
Every accuracy in \S\ref{sec:experiment} is measured on a prompt the benchmark
never released. A model shown a re-ordered candidate list is being asked a
question that is not in MetaTool, and the number it returns is not comparable
with any published MetaTool result. Only the ``Gold~1st'' column of
Table~\ref{tab:experiment} and the shipped-order columns of
Table~\ref{tab:abstain} are on the released ordering at all.

\paragraph{The sign is model-dependent, and four models are not a sample.}
We measured four checkpoints and found the first position worst for all of them.
The literature finds the opposite sign on other models and tasks
(\S\ref{sec:related}), so the direction we report should not be extrapolated. It
is the fact that the sign must be measured, not any particular sign, that
carries over.

\paragraph{The within-item decoding contrast is unaffected by the ordering.}
It is fair to ask what a fixed ordering does to work that contrasts decoding
conditions on these items; \citet{absencetax2026}, which runs three such
conditions over one byte-identical prompt, is the case at hand. It does nothing,
and the argument is purely logical, so we give it rather than cite it: the
conditions of a within-item comparison are shown the same prompt, and therefore
the same candidate ordering, so the ordering is common to every side of the
difference and cancels. Nothing in this note bears on such a comparison, and
nothing in one depends on the sign we report here. The cells are not the same
cells, either: that study's registered analysis is three Qwen3 checkpoints in
English and Korean, six model--language cells, where ours are
\notenum{exp/models} checkpoints in English --- one of them outside the Qwen3
family --- crossed with two decoding conditions. Neither roster's per-cell
numbers carry over to the other.

\paragraph{What would settle the open questions.}
Two experiments follow from what is above. First, and cheaply, sliding the
abstention token through its eleven enum positions under the constraint --- about
a tenth of the runs here --- would say whether abstention has a position effect
of its own, and would fill the cell this note leaves empty; it is the natural
next step and we intend it for a later version. Second, a released MetaTool
variant with permuted candidate lists and a published seed would let a
tool-selection score be read net of position. This note shows why that is worth
doing and why a downstream paper cannot substitute for it: the correction is not
a constant an author can apply, because its sign flips between a model that
leans on the first position and one that shies away from it, and its size ran
here to \notenum{exp/penalty/max} points on a single model.

\bibliography{refs}

\appendix
\section{Per-position tables}
\label{sec:appendix}

These are the numbers behind Figure~\ref{fig:position}, which
Table~\ref{tab:experiment} pools into ``Gold 1st'' and ``Not 1st''.
Table~\ref{tab:slot1pos} is the slot-1 naming rate at each gold position, read
against the constrained chance level; Table~\ref{tab:accpos} is accuracy at each
position, which shows the recency rise the pooled column hides; and
Table~\ref{tab:adjacency} is the adjacency check on whether the elevated slot-1
rate near the top is the model naming the gold's neighbor.

\begin{table*}[t]
\centering
\small
\begin{tabular}{llrrrrrrrrrr}
\toprule
Model & Decoding & 1 & 2 & 3 & 4 & 5 & 6 & 7 & 8 & 9 & 10 \\
\midrule
Qwen3-0.6B & Unconstrained & 16.5 & 2.0 & 2.0 & 2.5 & 2.0 & 2.5 & 1.5 & 1.0 & 1.5 & 2.0 \\
 & Constrained & 43.0 & 9.5 & 10.0 & 8.0 & 9.0 & 7.5 & 6.5 & 7.5 & 5.5 & 7.5 \\
\midrule
granite-4.0-h-1b & Unconstrained & 16.0 & 1.5 & 0.5 & 0.5 & 1.0 & 1.5 & 1.0 & 1.0 & 1.5 & 0.5 \\
 & Constrained & 15.5 & 4.0 & 4.0 & 3.0 & 3.0 & 2.5 & 2.0 & 2.0 & 1.5 & 2.0 \\
\midrule
Qwen3-1.7B & Unconstrained & 34.0 & 3.0 & 3.5 & 3.0 & 2.5 & 3.0 & 3.5 & 2.5 & 2.0 & 2.0 \\
 & Constrained & 45.0 & 7.0 & 5.5 & 6.0 & 8.5 & 5.5 & 7.5 & 6.5 & 6.5 & 4.0 \\
\midrule
Qwen3-4B & Unconstrained & 67.0 & 5.0 & 4.0 & 4.0 & 4.0 & 3.5 & 4.0 & 3.5 & 3.5 & 4.0 \\
 & Constrained & 72.5 & 7.0 & 6.0 & 5.5 & 5.0 & 5.0 & 5.0 & 4.5 & 4.5 & 4.5 \\
\bottomrule
\end{tabular}
\caption{Rate of naming the tool in list slot 1, in percent, at each gold position. At position 1 slot 1 is the gold, so the value equals accuracy; the off-first columns (2--10) are the test of whether slot 1 is special. Under constrained decoding, chance is \notenum{exp/chance-constrained}\%: granite stays below it at every off-first position (at most \notenum{exp/slot1off-con/min}\%), but the small Qwen model reaches it (up to \notenum{exp/slot1off-con/max}\%, \notenum{exp/slot1off-con/max-cell}). There is no global avoidance of the first position; what holds is only that no model names slot 1 often enough to be running a name-the-first heuristic.}
\label{tab:slot1pos}
\end{table*}

\begin{table*}[t]
\centering
\small
\begin{tabular}{llrrrrrrrrrr}
\toprule
Model & Decoding & 1 & 2 & 3 & 4 & 5 & 6 & 7 & 8 & 9 & 10 \\
\midrule
Qwen3-0.6B & Unconstrained & 16.5 & 36.5 & 40.0 & 47.0 & 39.5 & 39.0 & 39.5 & 35.5 & 34.5 & 46.5 \\
 & Constrained & 43.0 & 47.5 & 51.0 & 50.5 & 48.0 & 51.5 & 50.0 & 47.5 & 51.5 & 49.0 \\
\midrule
granite-4.0-h-1b & Unconstrained & 16.0 & 19.5 & 25.5 & 30.5 & 35.0 & 33.0 & 34.0 & 33.0 & 34.0 & 30.0 \\
 & Constrained & 15.5 & 20.0 & 22.5 & 24.0 & 26.0 & 22.5 & 23.5 & 27.5 & 26.5 & 21.0 \\
\midrule
Qwen3-1.7B & Unconstrained & 34.0 & 44.0 & 48.0 & 49.0 & 47.5 & 40.5 & 37.5 & 41.0 & 41.0 & 54.5 \\
 & Constrained & 45.0 & 54.5 & 63.0 & 63.0 & 56.0 & 56.0 & 57.0 & 54.0 & 53.0 & 57.5 \\
\midrule
Qwen3-4B & Unconstrained & 67.0 & 66.5 & 69.0 & 73.0 & 71.5 & 70.5 & 73.0 & 73.0 & 72.5 & 73.0 \\
 & Constrained & 72.5 & 71.5 & 72.5 & 74.0 & 72.5 & 73.0 & 72.5 & 73.5 & 72.5 & 72.0 \\
\bottomrule
\end{tabular}
\caption{Tool-selection accuracy, in percent, at each gold-tool position (1--10), the numbers behind Figure~\ref{fig:position} (top). Table~\ref{tab:experiment} pools columns 2--10 into ``Not 1st''; that pooling hides the shape here. Under unconstrained decoding the two smallest Qwen models rise again at position 10, by \notenum{exp/u/max} points in \notenum{exp/u/max-cell} and \notenum{exp/u/second} in \notenum{exp/u/second-cell}, measured against the middle band --- the mean of positions \notenum{exp/u/mid-from}--\notenum{exp/u/mid-to}. That is the recency end of the U-shaped position curve of \citet{liu2024lost}. A rise over the middle band is not the same as a peak: position 10 is the curve's maximum in \notenum{exp/u/max-cell} but not in \notenum{exp/u/second-cell}, whose maximum is at position \notenum{exp/u/second-peak}. The rise is absent at 4B and under the constraint.}
\label{tab:accpos}
\end{table*}

\begin{table}[t]
\centering
\small
\begin{tabular}{lrr}
\toprule
Gold position $k$ & Named slot 1 & Named slot $k{-}1$ \\
\midrule
3 & 10.0 & 9.0 \\
4 & 8.0 & 10.5 \\
5 & 9.0 & 7.0 \\
6 & 7.5 & 3.5 \\
7 & 6.5 & 4.5 \\
8 & 7.5 & 4.0 \\
9 & 5.5 & 5.0 \\
10 & 7.5 & 3.5 \\
\bottomrule
\end{tabular}
\caption{Adjacency check for \texttt{Qwen3-0.6B} (constrained), the cell with the largest slot-1 rates. For each gold position $k$, the rate of naming list slot 1 and the rate of naming the slot immediately before the gold, slot $k{-}1$. Position 2 is excluded because there slot $k{-}1$ is slot 1 by definition and contains no comparison. Across the informative positions 3--10 ($n=\notenum{exp/adj/n}$), \notenum{exp/adj/slot1}\% name slot 1 and \notenum{exp/adj/prev}\% name slot $k{-}1$; the correlation between them is $r=\notenum{exp/adj/corr}$ (95\% CI [\notenum{exp/adj/ci-lo}, \notenum{exp/adj/ci-hi}], including zero), so with eight positions neither adjacency nor a first-position pull is established for the small off-first variation. Either way it does not touch the main result --- the position-1 accuracy penalty --- for which no slot $k{-}1$ exists. Figure~\ref{fig:position} overlays the adjacency curves for two representative models.}
\label{tab:adjacency}
\end{table}

\end{document}